# Automated 3D Damage Mapping of Historical Covered Timber Bridges Using Multi-View UAV Imagery

Aser M. Eissa[1], Siqi Chen[1], Shufan Liu[1], and Shanyue Guan[1,*]

[1] Bowen School of Construction, Purdue University, Lambertus Hall 4236, 363 N. Grant Street, West Lafayette, IN 47907, USA;

eissaa@purdue.edu (A.E.); Chen4469@purdue.edu (S.C.); liu3766@purdue.edu (S.L.); guansy@purdue.edu (S.G)

***** Author to whom correspondence should be addressed

# Abstract

Historical covered timber bridges require periodic inspection to assess their condition and identify visible damage that may indicate maintenance needs. The conventional visual inspection is labor intensive, subjective and constrained by the limitation of translating image observations into accurate structural damage information (e.g. crack lengths, locations). This study proposes a novel methodology for detection, mapping and quantification of structural damages on covered timber bridges. The proposed methodology integrates unmanned aerial vehicle (UAV) image acquisition, semantic segmentation, photogrammetric 3D reconstruction, and component-level damage quantification. Three deep-learning-based semantic segmentation architectures, U-Net and DeepLabv3+ (convolutional neural networks) and SegFormer (a transformer-based network), were adopted and evaluated for pixel-level identification of multiple visible damage classes across different covered timber bridges. SegFormer was found to provide the optimal results in terms of mean intersection-over-union and Dice score equal to 0.693 and 0.819 correspondingly. Separately from the semantic-segmentation evaluation, a reference set of 45 visible defects was used to assess 3D damage localization, component assignment, and geometric quantification. The resulting mean absolute percentage error was 5.8% for measuring crack length and 7.1% for identifying affected surface area, while in total 95.6% of the evaluated defects were assigned to the correct bridge component. Through providing the damage type, spatial location, associated bridge component, crack length, affected surface area, and source-image confidence, the proposed framework supports objective and spatially organized inspection documentation.

* Corresponding author

**Keywords:** Drone; historical covered bridge; semantic segmentation; photogrammetry; 3D damage mapping; bridge inspection.

# 1. Introduction

Historical covered timber bridges form a unique group of transportation infrastructures in which functionality is merged with historical and cultural significance. Continuous functioning of covered bridges necessitates periodic inspection of timber structural elements, their connections, and other components that may deteriorate after extended exposure to environmental and operational loads. Environmental aging, Ultra Violet radiation, traffic load, mechanical damage can result in visible signs of damages on timber structures in the form of checking, splitting, staining, surface damage, and localized material loss (Fountoukidou et al. 2024). Metal bolts, plates, straps, and other connectors may suffer from visible corrosion as well (Lebow et al. 2012; Ross and Wang 2025). Therefore, the successful inspection process implies not only detection of visible damages but also systematic recording of its location and extent.

Conventional bridge inspection is mostly based on the principles of visual examination and engineering assessment (Bartczak et al. 2025). However, visual inspection can be time-consuming and limited by issues related to access, lighting conditions, viewing distance, and occlusion. More importantly, conventional inspection records are usually documented via photographs, written descriptions, sketches, and condition ratings. While such records give essential information, they are usually fragmented and do not represent continuous spatial condition of the bridge since individual photographs do not associate quantitative damage measurements with particular bridge components. Also, visual inspection of the timber surface is limited to the assessment of surface condition without revealing hidden damage (Ross and Wang 2025). One of the promising approaches to address these challenges is utilizing unmanned aerial vehicles-based sensing.

Unmanned aerial vehicles (UAVs) have become increasingly useful for bridge inspection because they can acquire high-resolution imagery from difficult-to-access areas and support automated data acquisition, photogrammetric reconstruction, and image-based damage assessment (Morgenthal et al. 2019; Feroz and Dabous 2021). Recent studies have further demonstrated the use of UAVs for image-quality assessment, 3D reconstruction, automated damage detection, and spatially organized bridge inspection workflows (Wang et al. 2024; Panigati et al. 2025; Bartczak et al. 2025). Earlier studies focusing specifically on timber bridges established the feasibility of UAV-based inspection for these structures. Seo et al. (2019) further examined UAV inspection of an in-service glued-laminated timber arch bridge and documented damage associated with individual bridge components. However, image collection alone does not provide a structured condition record that links detected damage to its physical location, structural component, and measurable extent.

The recent advances in computer vision and deep learning techniques can be used for automated UAV inspection imagery interpretation. Deep convolutional neural networks have been shown capable of recognizing various types of structural damages on visual images (Cha et al. 2018). Semantic segmentation identifies pixel-level damaged areas in addition to recognizing the damage in the image. To investigate how different semantic-segmentation approaches perform under the complex visual conditions of covered timber bridges, three representative architectures were selected. U-Net (Ronneberger et al. 2015) was adopted as a conventional convolutional neural network architecture that preserves detailed spatial information during image segmentation; DeepLabv3+ (Chen et al. 2018) was selected to represent a convolutional approach that analyzes image features at multiple spatial scales to identify damage regions of different sizes; and SegFormer (Xie et al. 2021) was included as a transformer-based architecture capable of analyzing relationships among different image regions, allowing the model to consider broader visual context when distinguishing damage from natural timber textures. Together, these models provide a comparison among conventional convolutional, multi-scale convolutional, and transformer-based segmentation approaches. Previous UAV-assisted bridge studies have demonstrated the feasibility of deep learning, transfer learning, and automated damage detection for bridge inspection (Ayele et al. 2020; Aliyari et al. 2021; Li et al. 2023), supporting the application of these segmentation approaches to UAV imagery. Jeong et al. (2022) also used UAV imagery, convolutional neural network damage recognition, image visibility enhancement, and quantitative measurement to analyze damages of concrete specimens, cross-laminated timber members, and in-service timber bridge.

Automated damage segmentation on covered timber bridges is challenging because timber surfaces contain natural textures, knots, staining, shadows, fasteners, and substantial illumination variations that can resemble actual damage. The damage classes are also highly imbalanced, with broad regions of moisture staining or weathering occupying many more pixels than thin cracks, localized material loss, or connector corrosion. In addition, UAV surveys typically produce highly overlapping image sequences, so random train-test splitting may place visually similar observations of the same bridge components in both datasets and lead to overly optimistic performance estimates. To address this issue, the present study evaluates model generalization using a leave-one-bridge-out strategy in which the test bridge is completely excluded from model development.

While semantic segmentation provides information about the boundaries of the damage within the individual image, the 2D segmentation mask does not specify the place where the respective damage occurs in 3D space of the bridge structure. Structure-from-Motion (SfM) and Multi-View Stereo (MVS) photogrammetry represent an important link between 2D imagery and 3D geometry because overlapping photographs allow estimating the camera parameters and performing 3D point cloud reconstruction (Westoby et al. 2012; Khaloo and Lattanzi 2017; Eissa et al. 2023). As a result, UAV-assisted photogrammetry has been actively researched in the domain of bridge inspection and digital modeling. Chen et al. (2019) evaluated imagery-based UAV bridge reconstructions with respect to the coverage, point density, noise, and geometric accuracy, while Mohammadi et al. (2021) evaluated UAV-photogrammetric and terrestrial laser scanning digital twins for bridge applications. Thus, 3D reconstruction is capable of providing the common spatial reference allowing organizing observations obtained from different camera positions.

Recent studies have increasingly integrated UAV imagery, deep learning, photogrammetric reconstruction, and 3D damage mapping for bridge inspection, demonstrating the feasibility of localizing and quantifying image-detected damage within reconstructed bridge geometry (Liu et al. 2020; Isailović et al. 2020; Perry et al. 2020; Mirzazade et al. 2021, 2023; Qi et al. 2025). These studies illustrate the progression from image-based damage detection toward spatially referenced 3D inspection information.

However, some gaps still exist in the case of historical covered timber bridges. First of all, most of the available literature on 2D-to-3D damage detection in bridges is focused on the concrete bridges and mainly on the detection of one particular type of damages such as cracking or spalling.

Secondly, the performance of the trained models evaluated with randomly divided sets of UAV images may be overly optimistic since adjacent images often show the same timber textures and bridge components. Validation on bridges that are completely excluded from model development is therefore necessary to assess whether the learned damage features can generalize across different structures. Thirdly, despite the previously performed works that showed the image-based damage detection and 3D localization, it is necessary to integrate image-based damage segmentation and 3D geometry reconstruction while preserving the spatial location of damages and enabling component-based interpretation and measurement.

The present study addresses these limitations by developing a UAV-based framework for visible damage detection, 2D-to-3D damage mapping, and component-level quantification in historical covered timber bridges. Specifically, the study contributes: (1) multi-class timber-damage segmentation using validation-optimized U-Net, DeepLabv3+, and SegFormer models; (2) cross-bridge generalization assessment using leave-one-bridge-out testing; (3) camera-based transfer of image-level damage predictions to photogrammetric 3D point clouds; and (4) component-level quantification of damage class, 3D location, crack length, and affected area, with validation at image, geometric, and component levels. Section 2 describes the investigated bridges, Section 3 presents the cross-bridge semantic-segmentation development, photogrammetric reconstruction, image-to-point damage transfer, component-level quantification, and validation framework. Section 4 presents the experimental results as well as the discussion, and Section 5 summarizes the primary conclusions and recommendations for future work.

# 2. Covered Timber Bridges Dataset

The experimental dataset comprised UAV imagery obtained from three historic covered timber bridges located in Parke County, Indiana, having distinctive geometries, timber appearances, lighting, and damage states – Mill Creek Covered Bridge, Catlin Covered Bridge, and West Union Covered Bridge. These three bridges were chosen for the initial multi-bridge evaluation in which an entire bridge could be withheld as a test case for the trained model. Figure 1 shows the locations of the three considered bridges in Parke County, Indiana, along with representative UAV imagery illustrating the variability of the bridge components, views, and visual conditions covered by the dataset. The image acquisition strategy emphasized coverage of accessible exterior and interior bridge surfaces from multiple viewpoints rather than relying only on vertically downward-facing images. The dataset comprised images captured from multiple angles including side-wall, portal, lower chord, truss, floor/ deck, roof-framing, and oblique viewpoints. The UAV imagery was collected from multiple viewpoints to support photogrammetric reconstruction, with the damage-detection and quantification analyses focusing on visible deterioration of accessible bridge components. The proposed methodology is applicable to both primary load-carrying members, such as truss chords, verticals, and diagonals, and secondary or protective components, provided that their surfaces are sufficiently captured in the UAV imagery and represented in the reconstructed 3D point cloud. Each bridge was processed separately to maintain a clear correspondence among its UAV images, reconstructed geometry, camera parameters, segmentation results, and component-level damage inventory.

In total, ~2,850 red-green-blue (RGB) images were retained after image-quality screening. Images were considered usable when the bridge surface was sufficiently in focus, adequately exposed, and clearly visible for subsequent image analysis and photogrammetric processing. Images with severe motion blur, substantial over- or underexposure, major occlusion, or insufficient visible bridge content were excluded. The dataset included ~630 images of Mill Creek Bridge, ~1,500 images of Catlin Covered Bridge, and ~720 images of West Union Covered Bridge.

Out of the mentioned images, ~650 images were annotated manually for the development and evaluation of the semantic segmentation model. Images used for annotation were selected to cover different bridge components, damage classes, lighting environments, distances between the camera and the surface, and viewpoints rather than adjacent images of the same short flight sequence. Table 1 summarizes bridge-level image counts and the leave-one-bridge-out approach applied in the experiments to withhold one bridge at a time as a test case while using another two for the model training.

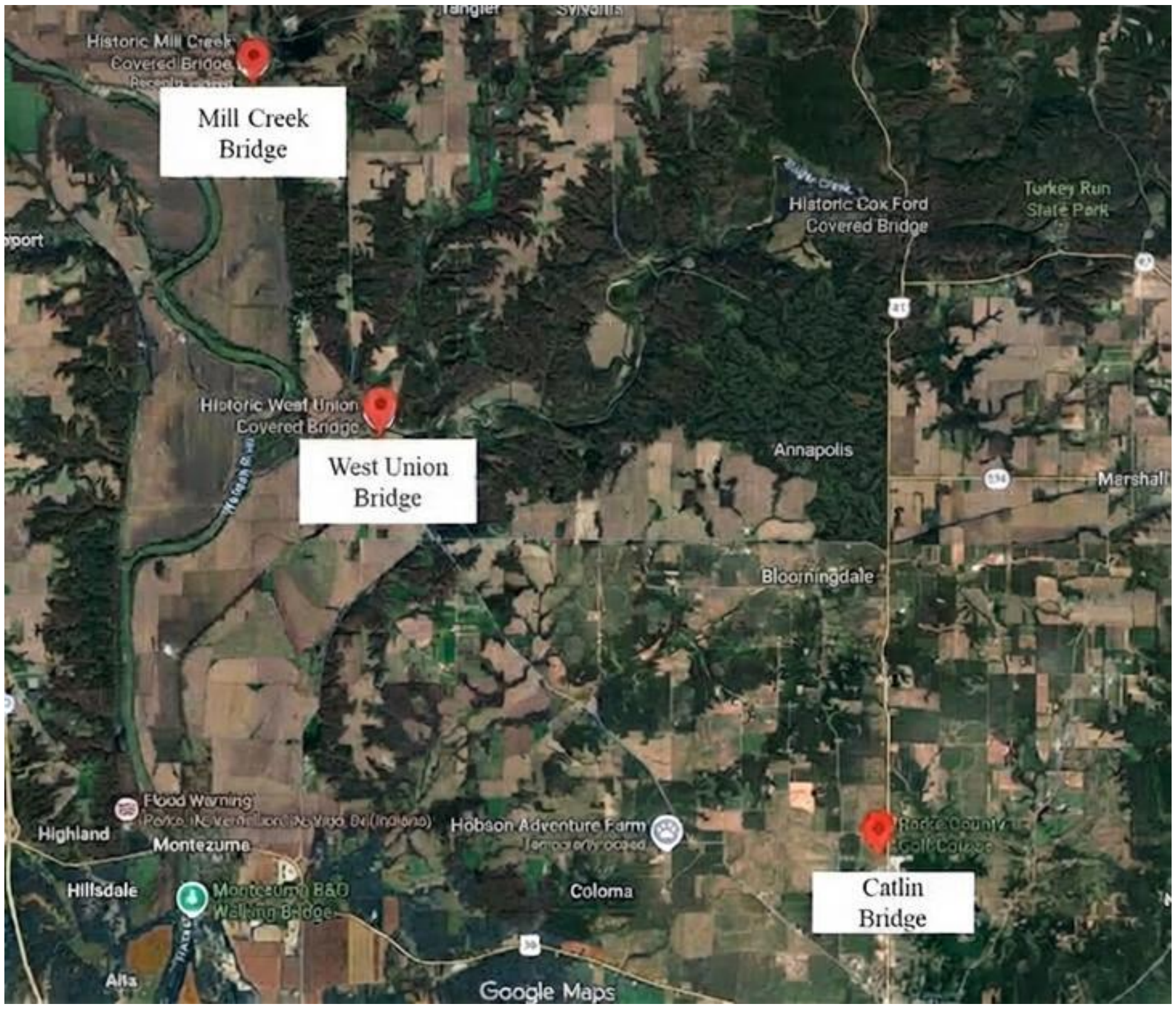

(a)

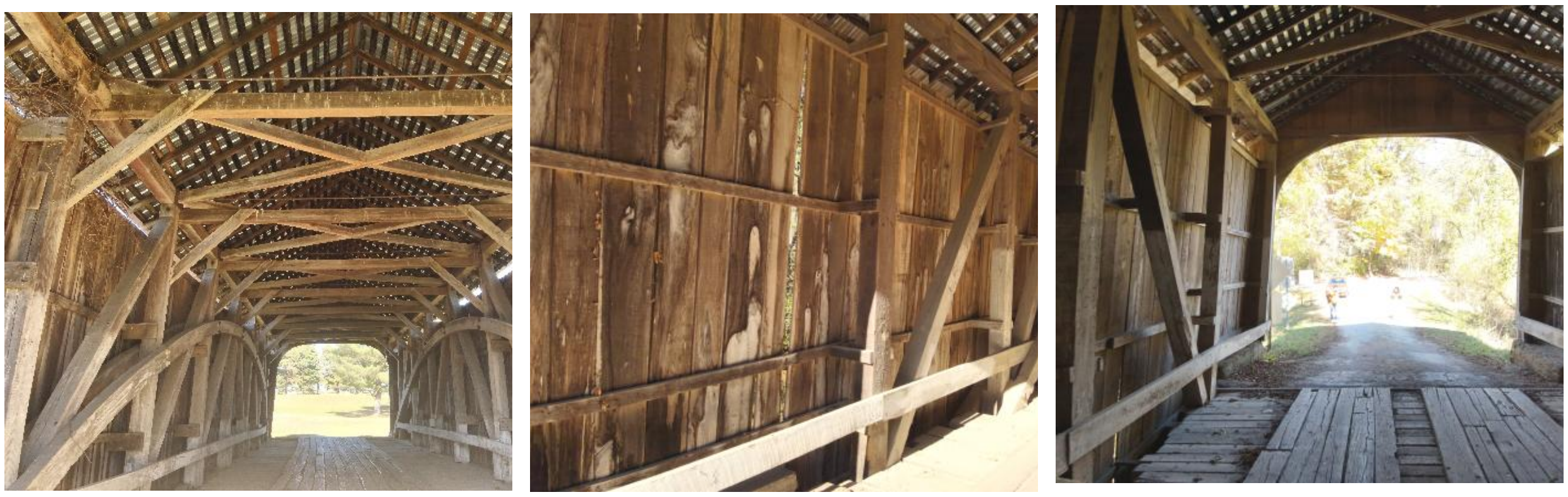

(b) (c) (d)

**Figure 1. Locations and representative UAV imagery of the investigated covered timber bridges: (a) locations of Mill Creek, West Union, and Catlin Covered Bridges in Parke County, Indiana; and representative UAV images from (b) Mill Creek, (c) West Union, and (d) Catlin Covered Bridges, respectively**

**Table 1. Bridge-level image counts and leave-one-bridge-out test folds.**

| Bridge | Retained RGB images | Held-out test fold |
| --- | --- | --- |
| Mill Creek Covered Bridge | 629 | Fold 1 |
| Catlin Covered Bridge | ~1,500 | Fold 2 |
| West Union Covered Bridge | ~720 | Fold 3 |
| Total | 2,849 | – |

# 3. Proposed UAV-Based Damage Assessment Framework

## 3.1 Overall Framework and Semantic-Segmentation Development

The proposed methodology combines deep learning and photogrammetric 3D reconstruction to transform images collected by UAV into a spatially organized and quantified inventory of damages. This framework consists of three main steps: 1) a new training procedure is developed for semantic-segmentation models on covered timber bridges; 2) damage detected in images is projected onto a photogrammetric 3D dense point cloud with the help of recovered camera geometry through SfM/MVS processing; 3) damages are analyzed and linked to specific bridge elements and translated into physical measures, including damages positions, crack lengths, and damaged surface areas. Figure 2 summarizes the complete methodology and illustrates the relationship between image-level segmentation, image-to-point correspondence, and component-level quantification.

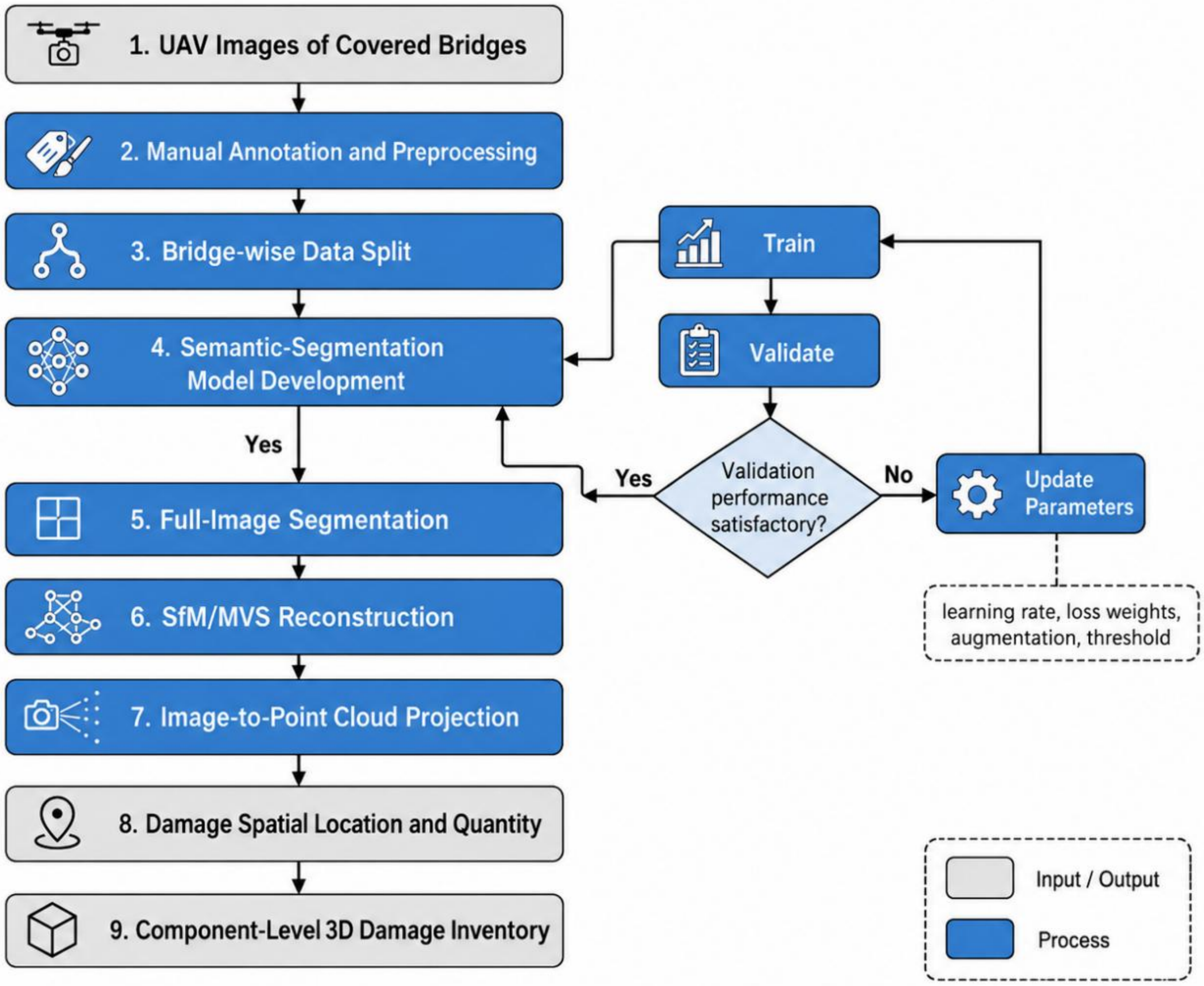

**Figure 2. Proposed UAV framework for semantic segmentation, photogrammetric 3D point-cloud damage mapping, and component-level quantification.**

To evaluate whether the segmentation models could apply to a bridge not represented during model development, a three-fold leave-one-bridge-out strategy was adopted. In each fold, imagery from 2 out of 3 bridges was used for training and validation, while the third bridge was withheld entirely for testing. Images within the two development bridges were grouped according to acquisition sequence before the training-validation partition so that adjacent or nearly identical UAV frames were not distributed across the two subsets. Approximately 15% of the development images were reserved for validation. No image or annotated pixel from the held-out bridge was used for model training, hyperparameter selection, or stopping decisions in the corresponding fold. This evaluation was adopted because highly overlapping UAV imagery can otherwise lead to optimistic performance when visually similar observations of the same timber members appear in both training and testing datasets. The annotated RGB images were divided into overlapping 512 × 512 pixel patches for model development. A 25% overlap was used to reduce truncation of cracks and other defects near patch boundaries. Patches containing foreground damage were preferentially retained, while a controlled proportion of background-only patches was included to expose the models to hard-negative conditions such as intact wood grain, knots, shadows, vegetation, fasteners, and naturally dark timber. Data augmentation was used to increase the diversity of the training samples and improve model robustness to variations in viewpoint, scale, illumination, and appearance that are common in UAV imagery of covered timber bridges. It also helped reduce overfitting to the limited manually annotated dataset. Augmentation included horizontal flipping, rotations, moderate scaling, random cropping, brightness and contrast adjustment, gamma perturbation, and mild color variation. Strong blur augmentation was avoided because minor cracks and checks can occupy only a few pixels and may disappear when high-frequency image information is excessively degraded.

Three semantic-segmentation architectures were investigated to represent different deep-learning approaches. U-Net was adopted as a conventional convolutional neural network that preserves detailed spatial information during image segmentation. DeepLabv3+ represented a convolutional approach that analyzes image features at multiple spatial scales, allowing the detection of damage regions with different sizes and shapes. SegFormer represented a transformer-based approach that considers relationships among different image regions to incorporate broader visual context into damage identification (Ronneberger et al. 2015; Chen et al. 2018; Xie et al. 2021). The U-Net implementation used a ResNet-34 encoder, DeepLabv3+ used a ResNet-50 backbone, and SegFormer used the MiT-B2 encoder. The encoders were initialized using ImageNet-pretrained weights and subsequently optimized using the covered timber bridge annotations rather than being trained entirely from random initialization. Because background pixels represented a substantially larger proportion of the dataset than several of the damaged classes, model training used a compound class-balanced loss combining weighted cross-entropy and multi-class Dice loss as shown in Equation (1).

$$L = (1 - \lambda) L_{WCE} + \lambda L_{Dice} \tag{1}$$

where $L_{WCE}$ denotes weighted cross-entropy, $L_{Dice}$ denotes the multi-class Dice loss, and $\lambda$ controls the relative contribution of the two terms. Class weights were calculated from the training data so that rare classes received greater influence during optimization without allowing a very small size class to dominate the total loss. Model optimization was performed using the AdamW optimizer (Loshchilov and Hutter 2019) for all three architectures to maintain a consistent optimization framework while allowing architecture-specific learning rates and weight-decay values. AdamW parameters were fixed at $\beta1 = 0.9$, $\beta2 = 0.999$, and $\varepsilon = 1 \times 10^{-8}$. The hyperparameters tested include learning rate, weight decay, batch size, Dice-loss weight, and foreground probability threshold. Candidate hyperparameter configurations were evaluated using only the validation subset of the two development bridges in each leave-one-bridge-out fold. The configuration achieving the highest macro mean intersection-over-union (mIoU) across the five foreground damage classes was selected. Macro mean IoU represents the arithmetic average of the IoU values calculated separately for the five foreground damage classes, giving each class equal weight regardless of the number of pixels it occupies. Crack recall was also monitored as a secondary metric to ensure that improvements in overall segmentation performance did not reduce the model’s ability to detect thin crack/checking features. The training process was stopped after 80 epochs or 10 epochs of no progress in validation. Table 2 provides an overview of the search spaces and the final values selected for the three models. The selected models were then applied for the inference on the entire UAV images instead of just the annotated subset. In this step, a segmentation model is applied to each image to get a class-probability map, and the highest probability over all foreground classes will be chosen. The probabilities of the five foreground classes were also recorded for confidence attributes in image-to-point transformation.

**Table 2. Hyperparameter search space and selected configurations for the semantic-segmentation models.**

| Parameter | Search range / setting | Models | | |
| --- | --- | --- | --- | --- |
| | | **U-Net** | **DeepLabv3+** | **SegFormer** |
| Optimizer | Fixed | AdamW | AdamW | AdamW |
| AdamW $\beta1$, $\beta2$ | Fixed | 0.9, 0.999 | 0.9, 0.999 | 0.9, 0.999 |
| Learning rate | $1×10^{-5}$ to $3×10^{-4}$ | $1.0×10^{-4}$ | $5.0×10^{-5}$ | $3.0×10^{-5}$ |
| Weight decay | $1×10^{-6}$ to $1×10^{-3}$ | $1.0×10^{-4}$ | $1.0×10^{-4}$ | $5.0×10^{-5}$ |
| Batch size | 4, 8, 12 | 8 | 8 | 8 |
| Dice-loss weight, $\lambda$ | 0.40–0.80 | 0.60 | 0.65 | 0.70 |
| Foreground confidence threshold | 0.35–0.65 | 0.50 | 0.45 | 0.45 |
| Maximum epochs | Fixed | 80 | 80 | 80 |
| Early-stopping patience | Fixed | 10 | 10 | 10 |
| Patch size / overlap | Fixed | 512×512 / 25% | 512×512 / 25% | 512×512 / 25% |

## 3.2 Damage Classes and Image Annotation

Within the collected images, the classes were divided into two categories: interested areas (damaged) and background areas (no damage). Five foreground classes were defined to represent damaged conditions of covered bridges that can be identified from RGB imagery: (1) cracks; (2) moisture-related staining, defined as localized discoloration visually consistent with prolonged moisture exposure but not interpreted as a direct measurement of moisture content; (3) material loss/missing timber, including localized section loss, holes, or missing wood; (4) surface weathering, representing broader degraded or eroded timber surface texture; and (5) connector corrosion, limited to visible corrosion on bolts, plates, straps, and other metal hardware. In addition, background areas included intact timber, painted or stained surfaces without annotated damage, vegetation, sky, floor/deck regions without visible defects, and other non-damage pixels. Pixel-level masks were manually generated for the selected images by delineating the visible boundaries of each damage class as consistently as image resolution permitted. Figure 3 presents a representative example of the annotation process, showing (a) the original RGB UAV image and (b) the corresponding pixel-level ground-truth mask containing the five visible damage classes and background.

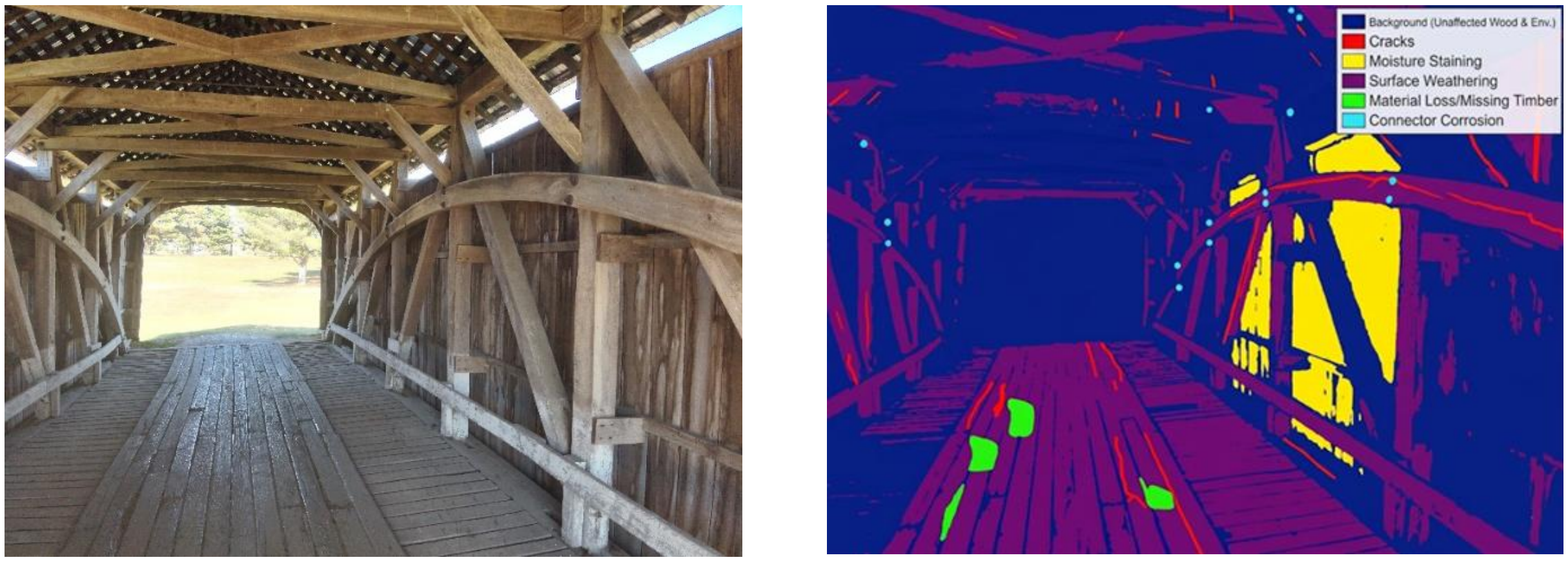

**(a)** **(b)**

**Figure 3. Representative annotated RGB patches for the five visible damage classes.**

## 3.3 3D Reconstruction and 3D Damage Mapping

Each covered bridge was reconstructed using an SfM and MVS photogrammetric workflow. Feature matching and bundle adjustment were first used to estimate camera intrinsic parameters, exterior camera orientation parameters, and sparse 3D geometry. Dense matching was then performed to generate a high-density 3D point cloud representing the visible bridge surfaces. Camera poses for interior images were recovered through image correspondences and bundle adjustment provided that the images were successfully aligned to the common reconstruction. The resulting reconstruction was georeferenced and expressed in metric units using the GPS coordinates recorded with the UAV imagery. Isolated points associated with vegetation, sky, moving objects, and weakly reconstructed regions were removed before the damage-transfer procedure. A critical output of the photogrammetric reconstruction was the geometric relationship between each UAV image and the reconstructed point cloud. For any image $v$, the calibrated camera parameters consisted of the intrinsic matrix $K_v$ rotation matrix $R_v$ and translation vector $t_v$. A reconstructed point $\mathrm{Xi} = [\mathrm{Xi}\ \mathrm{Yi}\ \mathrm{Zi}]^{\mathrm{T}}$ was projected into image v according to Equation (2).

$$u_{iv} = k_v (R_v X_i + t_v) \tag{2}$$

where $u_{iv}$ represents the homogeneous image coordinate. Figure 4 illustrates the image-to-point correspondence and damage-transfer procedure. For each reconstructed 3D point, the calibrated camera geometry was used to identify its corresponding pixel location in the UAV imagery, after which the segmentation probability at that pixel was transferred to the 3D point.

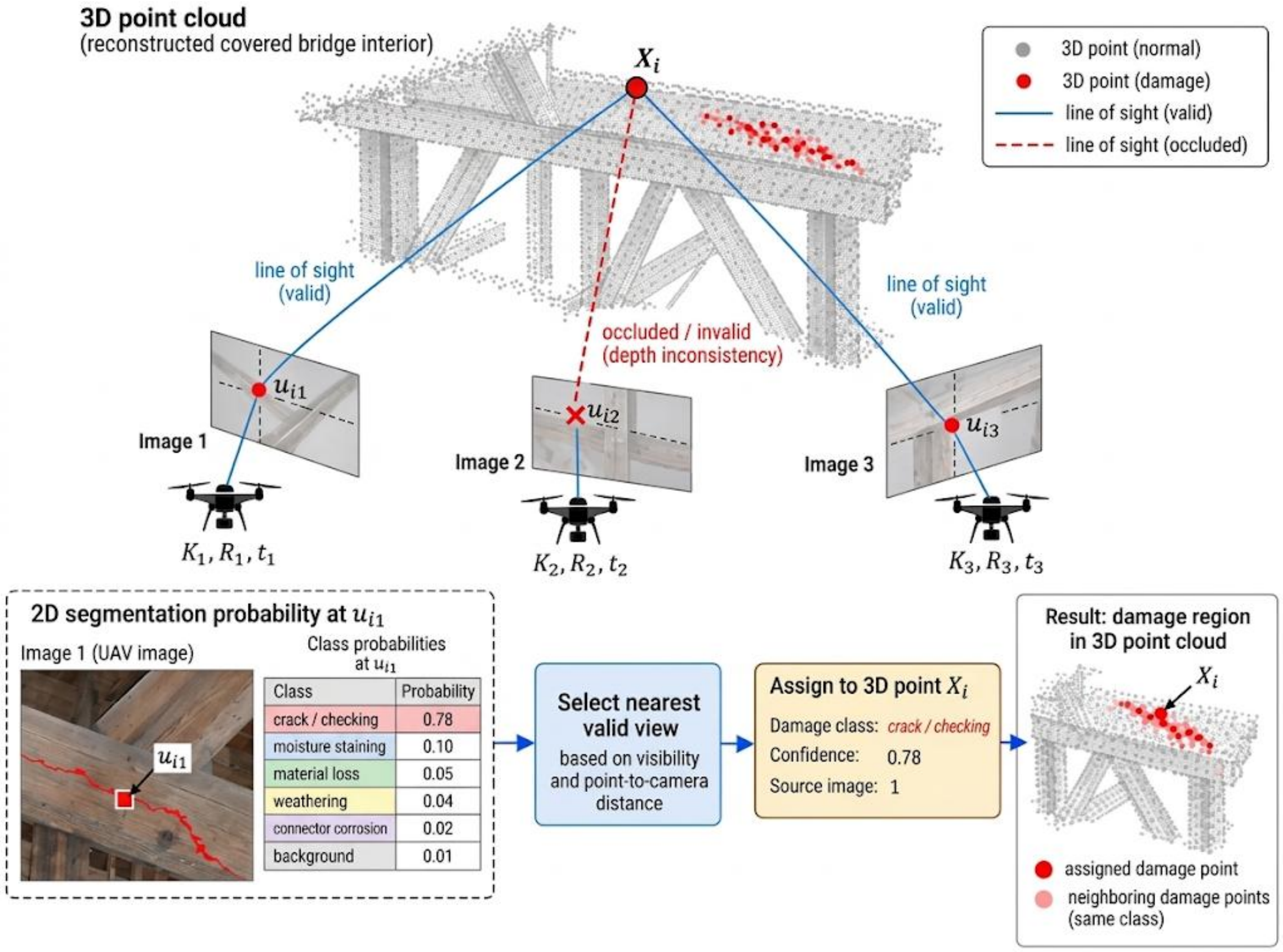

**Figure 4. Image-to-point damage transfer from segmented UAV images to the reconstructed 3D point cloud.**

This method allows obtaining unambiguous image-to-point correspondence without introducing the extra computational cost of 3D ray for every image pixel. Not all points which project within the boundaries of the image are visible for the camera due to potential occlusions of timber members. Thus, the point-image correspondence was considered valid only when the point was not only visible for the camera, but also had the positive camera depth value, was projected within the usable area of the image and fulfilled the visibility information or depth-consistency criterion from the photogrammetric reconstruction. This condition allowed preventing the damage information associated with a foreground member from being transferred to the occluded point behind it. The set of valid image correspondences for every reconstructed 3D point was computed using the calibrated camera geometry. If a 3D point had the visible image correspondences in more than one calibrated image, the closest point-to-camera distance among them was used for choosing the source observation. This nearest-valid-view criterion was introduced in order to choose the source observation with maximum expected spatial sampling of the local surface. This approach avoids additional empirical aggregation or weighting parameters. The damage-class probability associated with the corresponding pixel from the selected image was assigned to the point. The identifier of the source image and segmentation confidence were also preserved for traceability purposes. After transferring the information from the UAV images to the 3D points, the neighboring points of the same damage class were clustered in order to obtain the physical damage region. The elongated crack and checking damage regions were represented by 3D centerlines, and the others – by the areal clusters.

## 3.4 Damage Quantification

### 3.4.1 Crack Length

The damage-mapped point cloud was subsequently organized according to structural components so that damages could be reported in engineering terms rather than only as Cartesian coordinates. Each 3D point therefore retained both a damage attribute and a component identifier. Component boundaries were established semi-manually for the present study, while the subsequent assignment of mapped damage points to components was automatic.

The final damage inventory treated cracks separately from broader areal. Crack/checking damage was represented by a 3D centerline generated from the classified point cluster. A neighborhood graph was formed from the crack points, and the ordered centerline was extracted from the graph. Figure 5 illustrates the procedure used to convert the classified crack-point cluster into an ordered 3D centerline and to compute crack length from consecutive centerline points.

Crack length ($L_{crack}$) was then calculated from the cumulative 3D distance between consecutive centerline points using Equation (3)

$$L_{crack} = \sum_{m=1}^{m-1} (X_{m+1} - X_m) \tag{3}$$

Where $(X_{m+1} - X_m)$ is the Euclidean distance between those two consecutive 3D points.

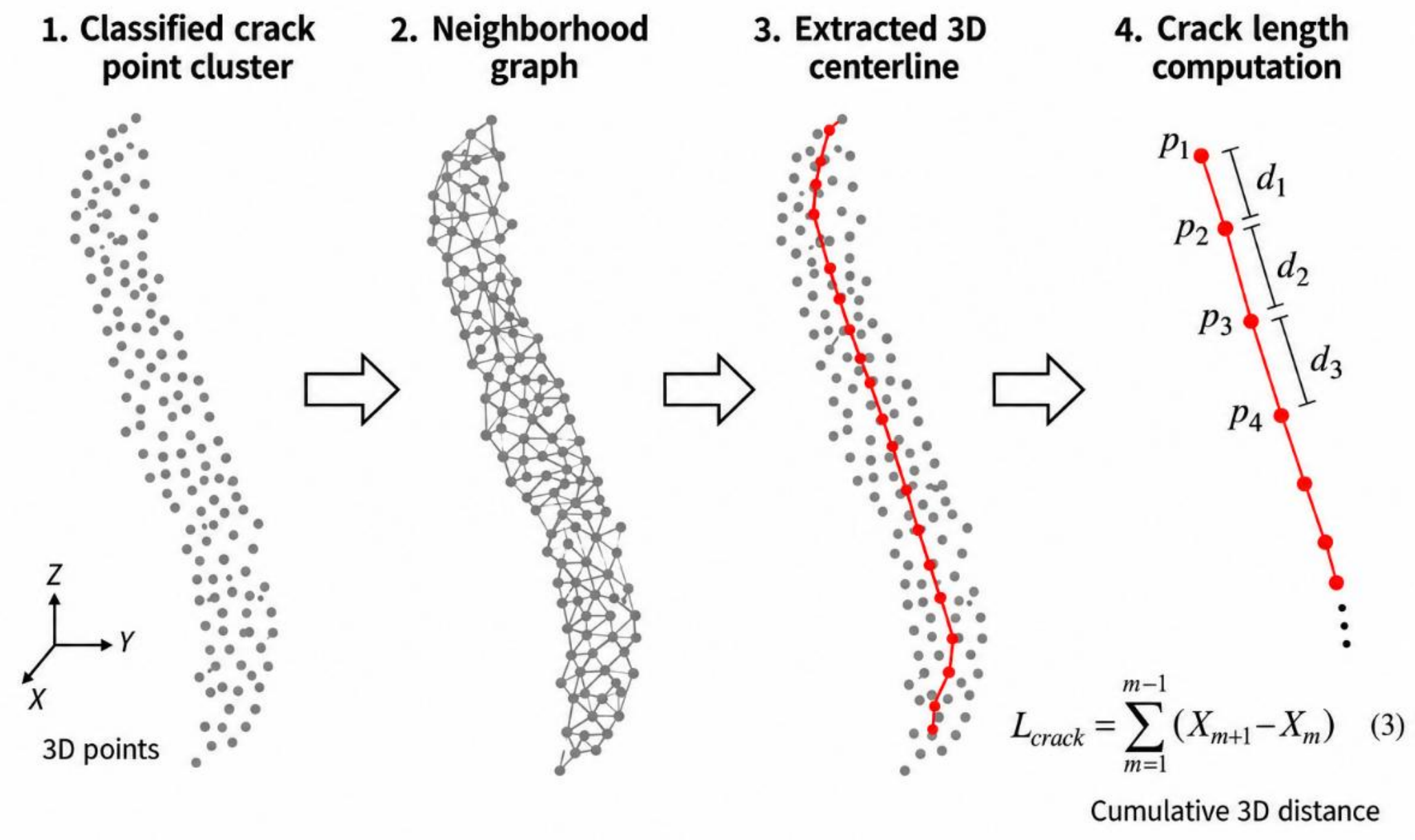

**Figure 5. Crack-length computation from a classified 3D crack-point cluster through neighborhood-graph construction, centerline extraction, and cumulative 3D distance calculation.**

### 3.4.2 Area Damage

For moisture-related staining, material loss/missing timber, surface weathering, and connector corrosion, affected surface area was used as the principal geometric quantity. Damage mapping remained point-cloud based; however, local surface triangulation was used as a numerical integration step to estimate physical area from the irregularly distributed 3D points. For each component surface, neighboring points were locally triangulated after removal of large gaps and unsupported connections. The affected area for class (c) was calculated by summing the areas of surface elements associated with mapped damage points using Equation (4)

$$A_{damage,c} = \sum_{q \in D_c} A_q \tag{4}$$

where $D_c$ represents the set of locally reconstructed surface elements belonging to damage class $c$ and $A_q$ denotes the physical area of surface element $q$. Thus, the segmentation predictions were transferred to the point cloud rather than to a mesh; the point cloud remained the primary carrier of the damage information, while local triangulation was used only to convert the classified 3D point distribution into a surface-area measurement. Each mapped defect was additionally assigned a unique identifier and stored with its damage class, component identifier, 3D centroid, longitudinal position along the component where applicable, segmentation confidence, source-image identifier, and crack length or affected area.

# 4. Experimental Results and Discussion

## 4.1 Experimental Setup and Evaluation Procedure

The experimental study was conducted using UAV imagery collected from three historical covered timber bridges. Image acquisition was performed using a DJI Mavic 3 Thermal (Mavic 3T), a rotary-wing UAV equipped with a 48-megapixel wide-angle RGB camera, a 12-megapixel telephoto camera, and a 640 × 512 thermal camera. The aircraft uses a three-axis gimbal and has a maximum flight time of approximately 45 minutes without accessories. Only RGB imagery was used for the semantic-segmentation and photogrammetric analyses presented in this study. Figure 6 shows the UAV platform and Table 3 summarizes the relevant platform specifications.

UAV image acquisition was conducted by a single pilot, with flight operations combining onboard obstacle avoidance and manual flight control to navigate around timber trusses, connections, and roof framing. [1]Data collection required approximately 20 minutes per bridge and was completed within a single flight without battery replacement. One SD card was used to store the acquired imagery. The approximately 45-minute maximum flight time specified by the manufacturer was therefore sufficient for image acquisition at each bridge under the conditions of this study.

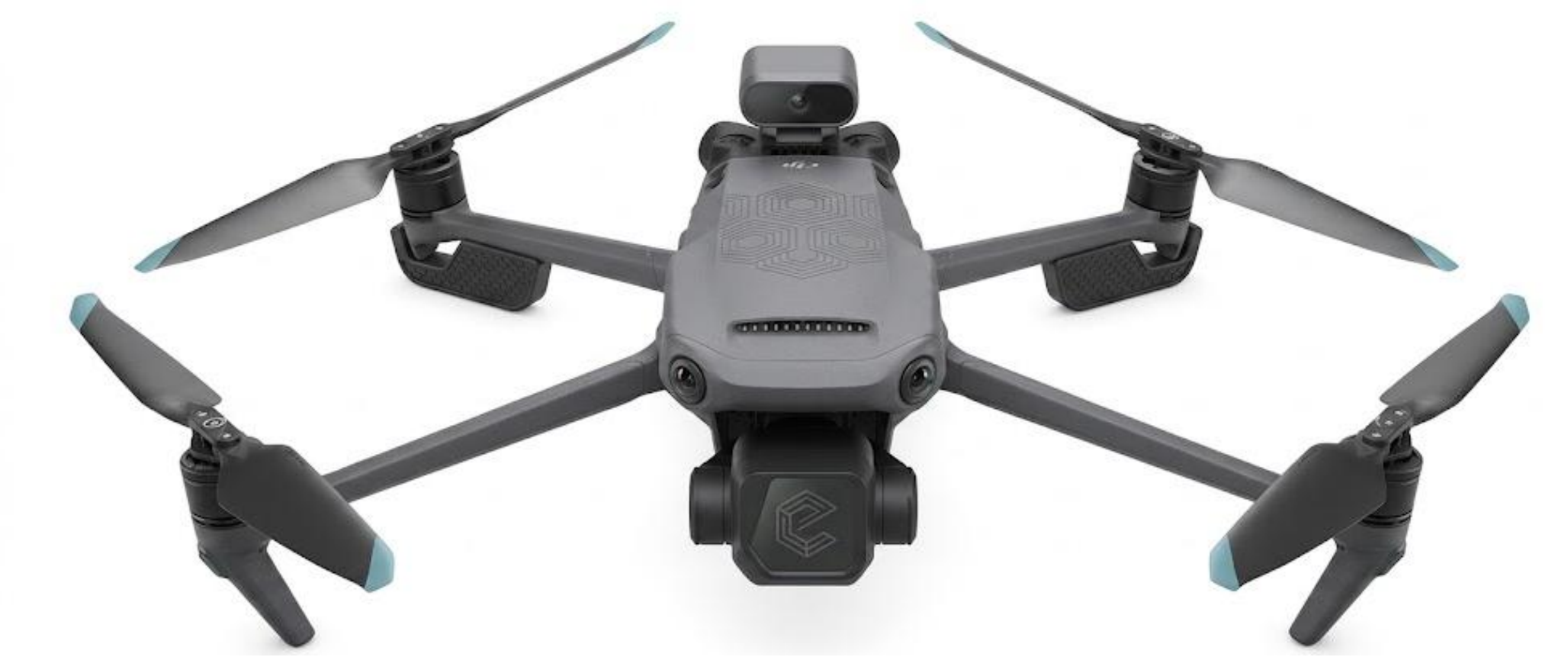

**Figure 6. DJI Mavic 3 Thermal UAV platform.**

Table 3. Specifications of the DJI Mavic 3T UAV used for image-based covered bridge reconstruction.

| Component | Specification |
| --- | --- |
| UAV platform | DJI Mavic 3 Thermal (Mavic 3T) |
| Platform type | Rotary-wing UAV |
| Wide-angle camera | 1/2-inch CMOS sensor, 48 MP |
| Telephoto camera | 1/2-inch CMOS sensor, 12 MP |

[1] In the United States, UAV operations subject to Federal Aviation Administration (FAA) Part 107 regulations require a certificated remote pilot in command. Under the National Bridge Inspection Standards (NBIS), official bridge inspections must also satisfy applicable Federal Highway Administration (FHWA) personnel qualification requirements, including those for a qualified inspection team leader. UAV imagery may supplement bridge inspections but does not replace the visual and physical evaluations required for comprehensive structural condition assessment.

| | |
|---|---|
| Thermal camera fjd | 640 × 512 pixels |
| Stabilization | 3-axis gimbal |
| Maximum flight time | Approximately 45 minutes without accessories |

The experimental evaluation involved leave-one-bridge-out cross-validation procedure introduced in Section 3. During the evaluation procedure in each fold, images from two bridges were employed to train models, whereas the remaining one was not used in the training and was utilized for testing. The training images were split into training and validation parts, the latter was used to choose an optimal configuration and a stopping criterion. Next, the selected model was evaluated using manually annotated images from the held-out bridge. Segmentation performance was assessed using precision, recall, intersection-over-union (IoU), and Dice/F1 score by comparing predicted damage regions with manually annotated reference masks. Precision measures the proportion of pixels assigned to a damage class that are correctly classified, whereas recall measures the proportion of reference damage pixels successfully identified by the model. IoU measures the overlap between predicted and reference damage regions relative to their combined area, while Dice/F1 score provides a complementary measure of agreement between the predicted and reference regions. These metrics were selected to evaluate the ability of the models to correctly identify and delineate visible timber deterioration. Accurate damage segmentation is particularly important in this study because errors in the predicted damage boundaries can affect the subsequent 3D localization and quantification of crack length and affected surface area.

Next, the chosen segmentation algorithm was applied to the UAV imagery and damage probability maps were generated. The 3D geometry of each bridge was recovered independently by SfM/MVS photogrammetric reconstruction, and then the recovered geometry was used to map damage predictions to the corresponding 3D point clouds and localize and assign them to the specific structural components, estimating crack lengths or affected surface area.

The proposed framework was tested at three levels: (1) image-level segmentation quality assessment using manually annotated imagery of the held-out bridge, (2) 3D localization and component-assignment quality using manually reviewed reference defects, (3) geometrical estimation quality using reference crack lengths and affected surface areas computed from the high-resolution UAV imagery and 3D geometry.

## 4.2 Photogrammetric Reconstruction and Segmentation Performance

The UAV image sets produced dense photogrammetric point clouds for all three covered timber bridges, with the major exterior and interior timber components represented sufficiently for the image-to-point damage transfer. From the 2,849 retained images, 2,817 were successfully aligned, corresponding to an overall alignment rate of 98.9%. The alignment rates were 99.0% for Mill Creek, 98.7% for Catlin, and 99.0% for West Union. Mean bundle-adjustment reprojection errors ranged from 0.59 to 0.66 pixels among the three bridges, indicating consistent image-to-camera geometry for the subsequent 2D-to-3D correspondence. Figure 7 presents the resulting dense point clouds of the three covered bridges.

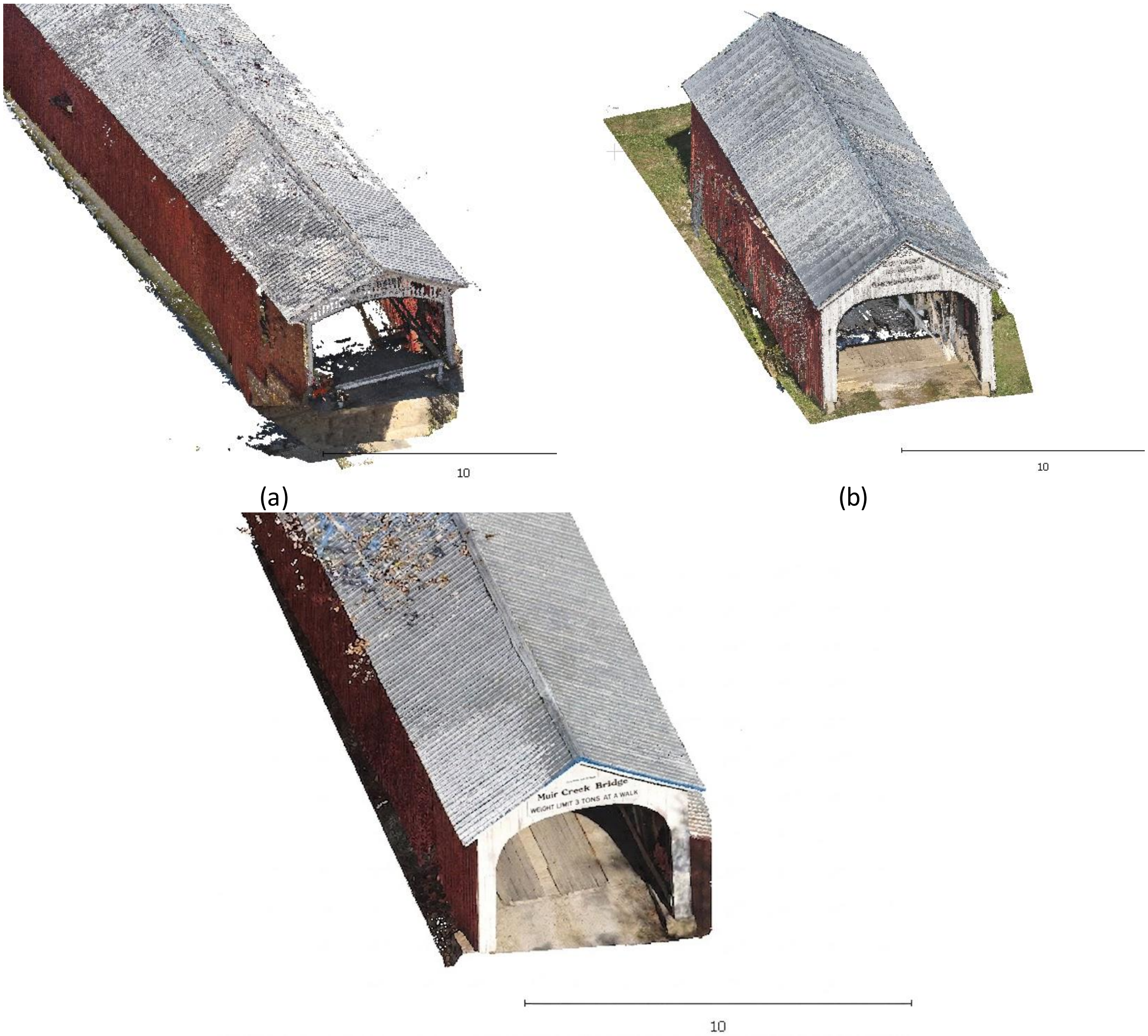

(c)

**Figure 7. Photogrammetric reconstruction results for (a) Catlin, (b) West Union, and (c) Mill Creek bridges. (10 is the scale factor)**

All segmentation results reported below correspond to the validation-selected configurations summarized in Table 2 in the previous section. Using the same leave-one-bridge-out evaluation protocol for all three architectures, the comparison therefore reflects differences in model performance after bridge-specific transfer learning and validation-based hyperparameter selection rather than differences caused by an arbitrary common training configuration. Among all three models, SegFormer achieved the highest overall cross-bridge performance, with a macro mean

IoU of 0.693, Dice/F1 of 0.819, precision of 0.846, and recall of 0.801. DeepLabv3+ ranked second with a mean IoU of 0.651, followed by U-Net at 0.583. The leave-one-bridge-out results were relatively stable for SegFormer, with mean IoU values of 0.693, 0.681, and 0.705 when Mill Creek, Catlin, and West Union were withheld, respectively. The lower performance for Catlin was associated with stronger illumination variation, darker interior timber surfaces, and a wider range of camera-to-surface distances. The per-class results further illustrate the difficulty of timber-damage segmentation. Moisture-related staining achieved the highest IoU of 0.781 because it generally formed relatively broad and visually continuous regions. Connector corrosion, material loss, and surface weathering achieved IoU values of 0.742, 0.714, and 0.675, respectively. Crack/checking remained the most difficult class, with a best IoU of 0.568. DeepLabv3+ slightly outperformed SegFormer for this class, suggesting that local convolutional features remained advantageous for thin and discontinuous crack patterns, whereas SegFormer provided better overall performance for broader classes requiring larger contextual information. The overall model performance and best per-class segmentation results are summarized in Table 4. From an inspection perspective, these results indicate that broader deterioration regions, such as moisture-related staining, can be identified more consistently than thin cracks and checks. The lower segmentation performance for cracks is particularly important because incomplete or inaccurate detection of narrow damage regions may affect the estimation of crack length after transferring the predictions to the reconstructed 3D point cloud. Therefore, the segmentation results should be interpreted not only as measures of model performance but also in terms of their implications for the reliability of subsequent damage quantification.

Figure 8 compares representative predictions from the three segmentation models with the manually prepared reference masks. Overall, the models were able to identify and delineate the major visible damage regions, with stronger agreement observed for broader damage classes such as moisture-related staining, consistent with the quantitative results. Despite this overall agreement, several misclassification patterns were observed. False negatives occurred most frequently for thin, low-contrast cracks, small damaged regions partially obscured by connection hardware, and damage located on dark interior surfaces. These observations highlight the influence of timber texture, illumination, viewing distance, and occlusion on segmentation performance.

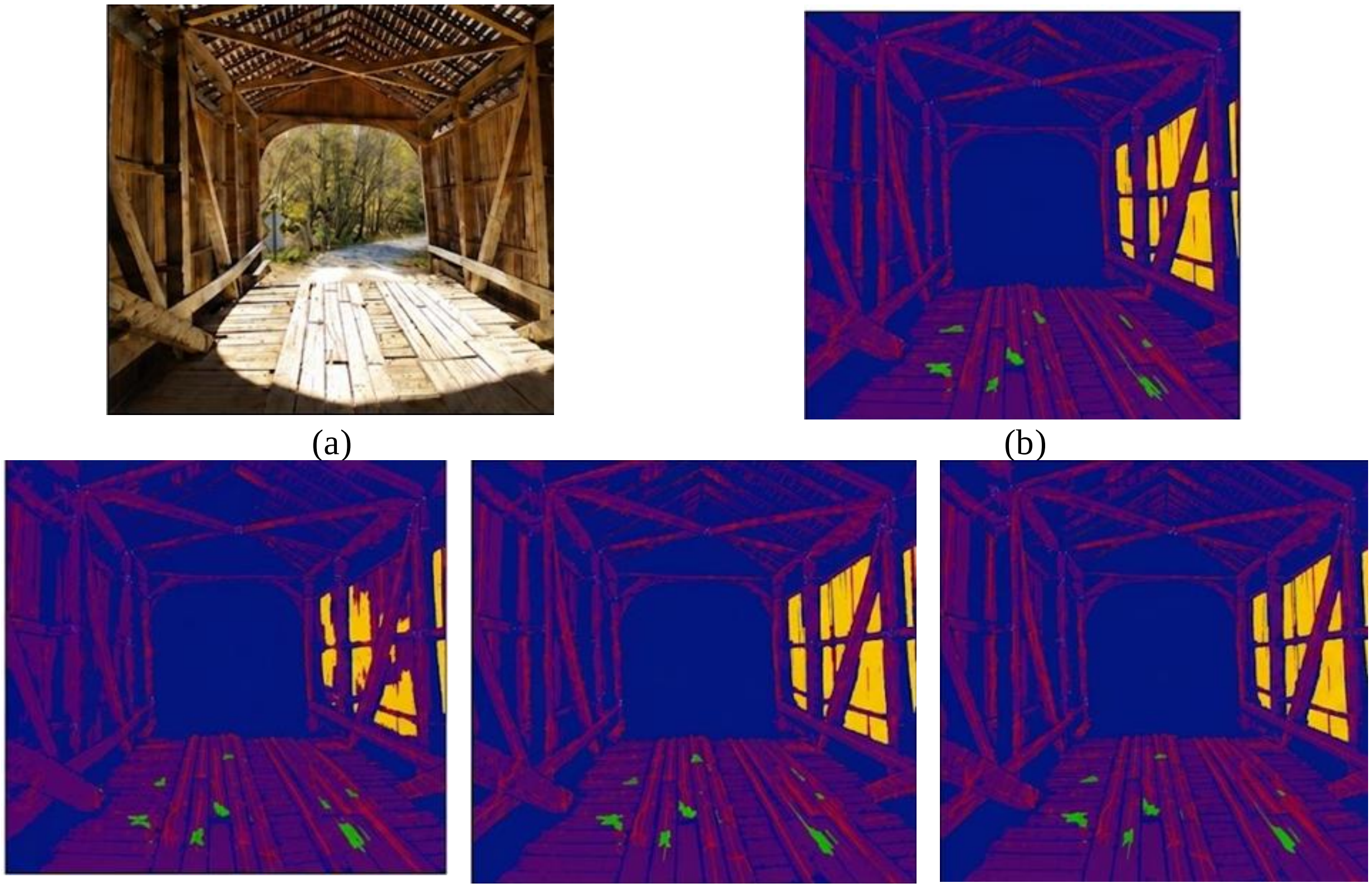

(a) (b)

(c) (d) (e)

**Figure 8. Qualitative comparison of semantic-segmentation results for visible defects in a covered timber bridge: (a) original RGB image, (b) manually annotated ground-truth mask, (c) DeepLabv3+ prediction, (d) U-Net prediction, and (e) SegFormer prediction.**

**Table 4. Optimized segmentation performance and best per-class results under leave-one-bridge-out evaluation.**

| Analysis | Model/Class | IoU | Dice/F1 | Precision | Recall |
| --- | --- | --- | --- | --- | --- |
| Overall model | U-Net | 0.583 | 0.736 | 0.789 | 0.707 |
| Overall model | DeepLabv3+ | 0.651 | 0.789 | 0.825 | 0.771 |
| Overall model | SegFormer | 0.693 | 0.819 | 0.846 | 0.801 |
| Per class | Crack/checking | 0.568 | 0.724 | 0.755 | 0.695 |
| Per class | Moisture staining | 0.781 | 0.877 | 0.889 | 0.865 |
| Per class | Material loss | 0.714 | 0.833 | 0.861 | 0.807 |
| Per class | Surface weathering | 0.675 | 0.806 | 0.824 | 0.789 |
| Per class | Connector corrosion | 0.742 | 0.852 | 0.884 | 0.822 |

## 4.3 Image-to-Point 3D Damage Mapping

After the segmentation performance comparison, the SegFormer model was applied to the complete usable UAV image set and the predicted damage classes were transferred to the reconstructed point clouds using the calibrated camera geometry. Thus, each 3D point in the map acquired the information about the damage class, probability score, and the source image ID. Figure 9 illustrates the 2D-to-3D mapping process. A representative UAV image and its predicted damage mask are shown together with the corresponding reconstructed point-cloud region. The mapped 3D points preserve the predicted damage class while locating the damage on the associated bridge component, demonstrating the transition from image-level semantic segmentation to spatially referenced inspection information.

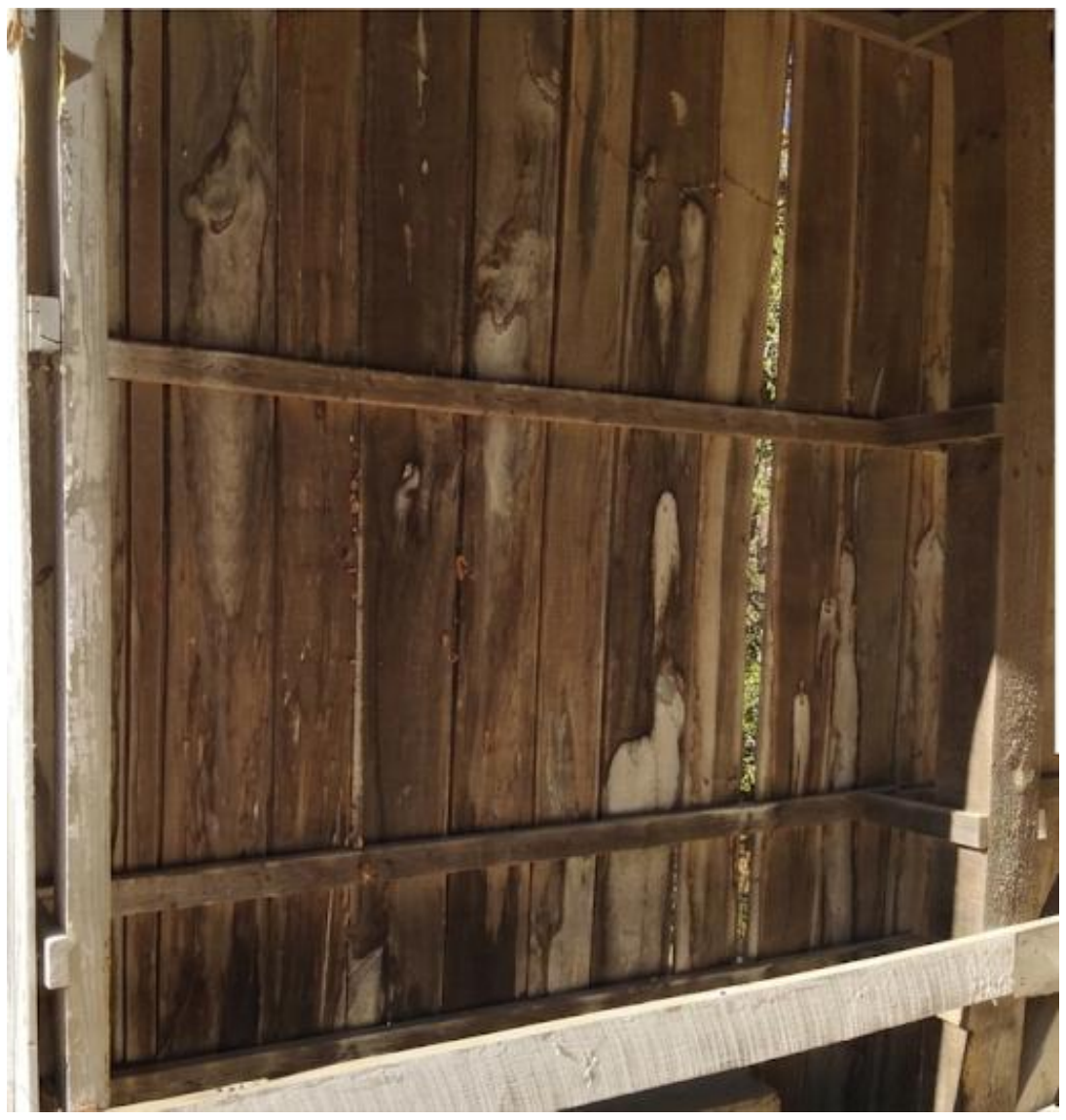

(a)

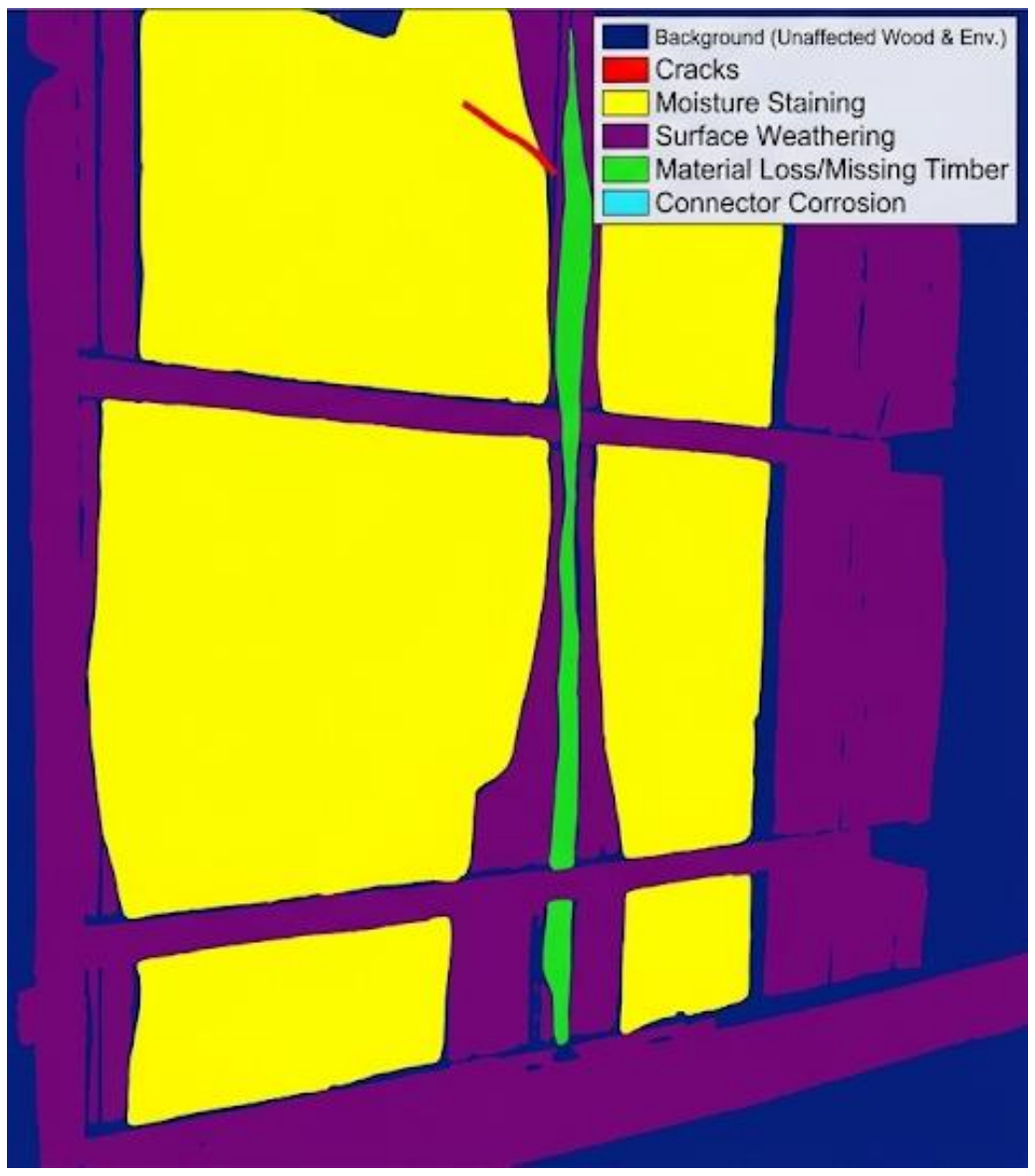

(b)

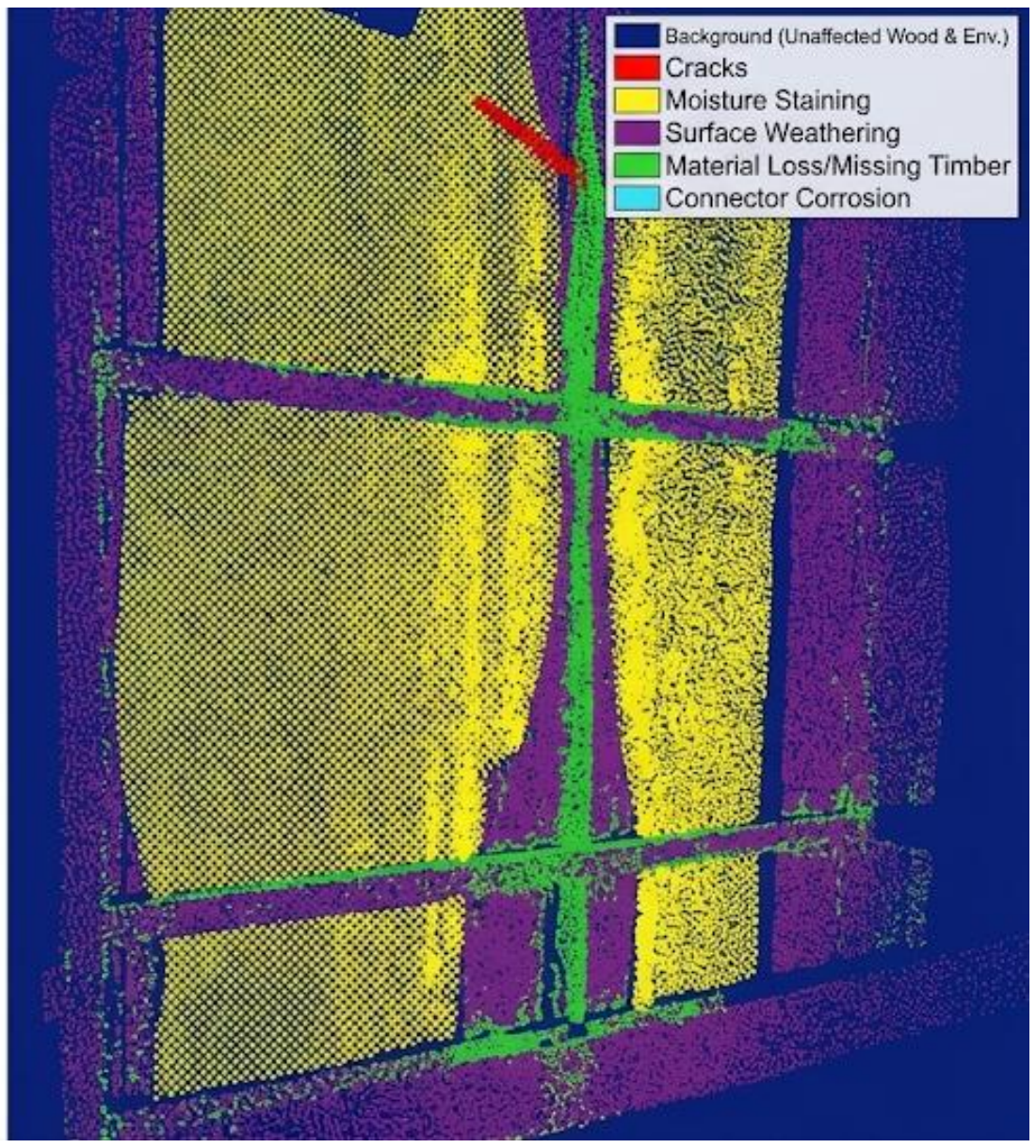

(c)

**Figure 9. Representative image-to-point 3D damage mapping: (a) UAV RGB image, (b) semantic-segmentation prediction, and (c) corresponding point-cloud region showing mapped damage points in component context.**

This allowed visualization of the damage in the 3D coordinate system of the reconstructed bridge and not as isolated 2D masks anymore. The mapped damage areas were correlated well with timber surfaces in the source images, especially the damage caused by the moisture (staining, weathering, etc.). However, mapping was challenging for very thin cracks and intersections between structural components and for dark or occluded interior surfaces since even small errors in the image plane could result in greater uncertainty of the mapping in 3D geometry. The points that did not correspond to the source images remained unclassified and were not considered as undamaged areas.

## 4.4 Component-Level Quantification and Reference-Based Validation

After image-to-point mapping, each 3D damage region was associated with its corresponding bridge component and stored within the bridge-level condition inventory. Across the three bridges, the mapped point-cloud results contained a total estimated crack/checking length of 34.7 m and 23.9 $m^2$ of visible areal damage. These quantities were distributed unevenly among the bridges, with Catlin bridge exhibiting the largest total crack length and affected area. Crack length was reported independently from areal damages because cracks are more appropriately characterized as linear defects, whereas moisture-related staining, material loss, weathering, and connector corrosion are represented primarily through affected surface area. The geometric quantification was evaluated using 45 representative defects for which reference quantities were established through manual interpretation of high-resolution UAV imagery and the corresponding scaled 3D reconstruction. The reference subset consisted of 18 crack/checking defects and 27 area damage regions. For crack/checking, the mapped point-cloud estimates produced an overall mean absolute percentage error of 5.8%. For area damages, the corresponding error was 7.1%. These values quantify agreement with the adopted image- and reconstruction-based reference procedure and should not be interpreted as accuracy relative to independent field measurements.

The manually reviewed reference locations were also used to evaluate 3D localization and component assignment. The mapped defect centroids produced a localization root mean square error (RMSE) of 18.4 mm relative to the reference locations identified within the reconstructed coordinate system. This value represents the agreement between the mapped defect locations and the reference locations within the reconstructed coordinate system and should not be interpreted as independently verified absolute positioning accuracy. 43 of the 45 evaluated defects were assigned to the correct individual component, corresponding to an overall component-assignment accuracy of 95.6%. The bridge-specific and overall segmentation, damage-quantification, and 3D validation results are summarized in Table 5. Errors were concentrated near component intersections. Error increased as defect size decreased. Small area defects were more sensitive to segmentation-boundary uncertainty and point-cloud sampling because a fixed localization or boundary error represented a larger fraction of the total affected region. A similar behavior was observed for short or discontinuous cracks and for crack segments partially obscured by knots or connection hardware.

**Table 5. Summary of segmentation, component-level inventory, and reference-based 3D validation results.**

| Metric | Mill Creek | Catlin | West Union | Overall |
| --- | --- | --- | --- | --- |
| SegFormer held-out mean IoU | 0.693 | 0.681 | 0.705 | 0.693 |
| Mapped crack/checking length (m) | 9.8 | 16.5 | 8.4 | 34.7 |
| Areal visible damage ($m^2$) | 6.4 | 11.8 | 5.7 | 23.9 |
| Reference-validation defects | 13 | 19 | 13 | 45 |
| Crack-length reference mean absolute percentage error (MAPE) | 5.4% | 6.2% | 5.6% | 5.8% |
| Affected-area reference MAPE | 6.7% | 7.8% | 6.6% | 7.1% |
| 3D localization RMSE (mm) | 16.8 | 20.1 | 17.2 | 18.4 |
| Component-assignment accuracy | — | — | — | 43/45 (95.6%) |

## 4.5 Discussion

The experimental results indicate that the primary contribution of the proposed framework extends beyond image-level semantic segmentation. Although the three segmentation models were developed and evaluated under the same bridge-wise framework, with SegFormer providing the strongest overall cross-bridge performance, the distinguishing capability of the proposed approach is the transition from 2D damage predictions to spatially referenced 3D bridge-condition information. The photogrammetric point cloud provides a unified coordinate system in which image-based damage classifications can be associated with their physical locations and structural components. Through the recovered camera geometry, semantic-segmentation outputs are transferred from image space to the bridge coordinate system, enabling damage localization, component assignment, and geometric quantification. This spatial context cannot be obtained from an isolated image mask alone and provides the basis for organizing damage observations within a component-level 3D inventory.

It is also notable how crucial it is to divide image-level recognition tasks from engineering interpretation. Pixel-level prediction will find the boundary of the damaged components but the reconstruction of the geometry is necessary to convert that observation into 3D coordinate. The point-cloud-based inventory created through this pipeline thus gives a much more convenient format of the inspection record than an image-only output. Component-level organization makes the 3D representation even more valuable. As has been shown in previous studies, image-based detection of damages, quantification of damage in timber bridges, localization in 3D space, and creation of photogrammetric visualization can be performed using UAV (Duque et al. 2018; Seo et al. 2019; Liu et al. 2020; Perry et al. 2020; Qi et al. 2025). However, the current workflow combines all these tasks – multi-class segmentation of timber damage, generalization testing on multiple bridges, mapping into the point cloud, component assignment, and quantification of geometry – into one pipeline. Thus, the final output can include not only the information about the presence of damage but also its 3D location, corresponding component, physical quantity, confidence of segmentation, and the image it comes from.

The proposed methodology is designed to identify, localize, and quantify visible deterioration across different bridge components, including both primary load-carrying members and secondary protective elements. The framework transfers image-based damage predictions to reconstructed 3D surfaces and associates the identified damage with individual bridge components. This enables the documentation of visible deterioration on structural members such as truss chords, verticals, and diagonals, as well as on secondary components, provided that sufficient image coverage and reconstruction quality are achieved. However, the structural significance of the detected deterioration depends on the function of the affected member and the characteristics of the damage. The presence of timber checks and splits does not necessarily indicate a reduction in load-carrying capacity, as their significance depends on factors such as location, orientation, depth, and loading conditions. Furthermore, the current study does not separately evaluate detection performance for primary and secondary components. Therefore, the proposed framework should be considered a complementary tool for documenting and quantifying visible deterioration rather than independently determining structural integrity or load-carrying capacity.

An additional limitation of the proposed framework is its reliance on visible surface characteristics obtained from RGB imagery. Timber deterioration caused by internal decay, insect activity, or other concealed defects may occur without visible indications on the surface and therefore cannot be reliably identified using the proposed image-based methodology alone. Visible indicators such as discoloration, material loss, or surface cracking may suggest areas requiring further investigation, but they do not establish the presence or extent of internal deterioration. Detecting concealed damage requires complementary inspection techniques, such as resistance drilling, ultrasonic testing, or other appropriate nondestructive evaluation methods. Integrating these methods with the proposed 3D damage inventory could provide a more comprehensive assessment of timber bridge condition.

Although the leave-one-bridge-out evaluation was adopted to assess model generalizability across different bridges, the training dataset was limited to three historical covered timber bridges. Timber surfaces exhibit substantial variability in wood species, grain patterns, knots, weathering conditions, staining, and illumination, which may affect the ability of deep-learning models to distinguish actual damage from natural material characteristics. While data augmentation and the inclusion of challenging background samples were used to improve model robustness, additional training data representing a wider range of timber species, surface textures, and deterioration conditions would further enhance model generalizability. Future research could incorporate images from laboratory timber specimens with different wood species and grain patterns, as well as historical bridge inspection reports containing documented damage conditions. Such datasets would provide additional examples of both damaged and undamaged timber surfaces and support more comprehensive evaluation of the proposed framework across diverse bridge conditions.

The proposed framework provides a spatially referenced 3D inventory of visible damage; however, its application to periodic bridge inspections requires additional considerations. Reliable identification of changes between successive inspections depends on consistent georeferencing, accurate alignment of reconstructed point clouds, and sufficient coverage of the same bridge components. SfM/MVS photogrammetric reconstruction can be affected by variations in camera positions, image overlap, illumination, and surface visibility between inspection periods. In addition, excluding images affected by motion blur, improper exposure, or occlusion may result in differences in point-cloud completeness and density, potentially complicating the comparison of damage locations and dimensions over time. These challenges are particularly relevant to covered timber bridges because interior truss members, connections, and roof framing may be difficult to observe consistently. Therefore, while the current framework supports the development of spatially organized damage inventories, reliable multi-temporal change detection would require additional registration procedures, consistent image-acquisition strategies, and validation of geometric accuracy across repeated inspections.

# 5. Conclusions

Covered timber bridges require periodic inspection because visible damage such as cracking, moisture-related staining, material loss, surface weathering, and connector corrosion can indicate maintenance needs at individual structural components. This study developed and evaluated a UAV-based framework for detecting visible damage in historical covered timber bridges and organizing the detected damage within a spatially referenced, component-level 3D inventory.

In order to evaluate the proposed workflow, UAV images were collected for three covered timber bridges. The U-Net, DeepLabv3+, and SegFormer models were optimized and evaluated with a leave-one-bridge-out strategy in order to assess their ability to generalize between bridges. SegFormer showed the best segmentation results with mean IoU 0.693 and Dice/F1 score 0.819. Based on the obtained image-based damage predictions, the corresponding damage was localized in the 3D point clouds via calibrated camera geometry and organized by bridge components. With respect to selected validation defects, the framework quantifies visible crack length with mean absolute percentage error of 5.8% and affected surface area with an error of 7.1%. The 3D localization error RMSE was 18.4 mm, while 95.6% of the validation defects were assigned to the correct bridge components. Thus, the results indicate that the combination of UAV imagery and photogrammetric 3D modeling can be utilized not only for documenting visible defects or detecting damages on image-level, but also for their 3D organization and quantification on component level. The obtained 3D damage inventory includes crack length, affected surface area, damage location, the corresponding bridge component, and the source image – thus, the obtained damage information is structured and quantitative in nature.

Future research will focus on applying higher-density close-range photogrammetry, LiDAR, and other 3D sensing technologies to quantify damage depth and volumetric material loss. Further studies will expand the dataset to include a larger number of covered timber bridges representing different structural configurations, timber species, grain patterns, surface conditions, damage types, and severity levels. Additionally, incorporating laboratory timber specimens and historical bridge inspection reports could increase the diversity of training samples and improve the generalizability of the deep-learning models across different timber characteristics and environmental conditions. Future studies will also investigate the application of the proposed framework to repeated bridge inspections to evaluate its ability to identify changes in damage conditions over time. This will require consistent image acquisition, accurate registration of point clouds reconstructed from different inspection periods, and evaluation of the effects of incomplete image coverage and reconstruction uncertainty on the reliability of damage change detection. Further research will also focus on evaluating the framework specifically for primary load-carrying timber components and investigating the relationship between visually detected deterioration and structural significance. Integrating complementary nondestructive evaluation techniques could also improve the identification of concealed timber deterioration that cannot be detected through RGB imagery alone.

### Author Contributions:

Conceptualization, S.G.; methodology, S.G. and A.E; data curation, S.G., A.E., S.C., and S.L.; resources, A.E., S.C.., S.L, and S.G. writing—original draft preparation A.E., S.C.., S.L, and S.G.; writing—review and editing, A.E., S.C.., S.L, and S.G.; supervision, S.G. All authors have read and agreed to the published version of the manuscript.

### Conflicts of Interest

The authors declare no conflict of interest.